\documentclass{article} % For LaTeX2e
\usepackage[margin=1in]{geometry}
\usepackage{times}
\usepackage{natbib}

\usepackage[utf8]{inputenc}
\usepackage[T1]{fontenc}
\usepackage{microtype}
\usepackage{xspace}
\usepackage{placeins}
\usepackage{amsmath,amssymb,amsfonts,amsthm,mathtools}
\usepackage{nicefrac}

\usepackage{graphicx}
\usepackage{booktabs}
\usepackage{multirow}
\usepackage{makecell}
\usepackage{float}
\usepackage{wrapfig}
\usepackage{subcaption}
\usepackage{multicol}

\usepackage[table,xcdraw]{xcolor}

\definecolor{darkblue}{rgb}{0,0,0.5}
\definecolor{darkgreen}{RGB}{50,100,0}
\definecolor{darkred}{RGB}{200,0,0}
\definecolor{lightblue}{RGB}{220,235,250}

\usepackage[ruled,linesnumbered]{algorithm2e}

\usepackage[many]{tcolorbox}

\usepackage{url}
\usepackage{hyperref}
\hypersetup{hidelinks}
\providecommand{\Loss}{\mathcal{L}}

\providecommand{\KL}{\mathrm{KL}}

\providecommand{\dataset}{\mathcal{D}}
\providecommand{\policy}{\pi}
\providecommand{\base}{\mathrm{base}}
\providecommand{\stu}{\mathrm{stu}}
\providecommand{\tea}{\mathrm{tea}}

\newcommand{\method}{\textbf{RCTS}\xspace}
\newcommand{\Ans}{\operatorname{Ans}}
\newcommand{\PG}{\mathrm{PG}}

\DeclareMathOperator{\clip}{clip}

\title{Reflection-Conditioned Teacher–Student Test-Time Reinforcement Learning}

\author{Jianghao Wu \and Weiqiang Wang \and Daniel F. Schmidt \and Jianfei Cai \and Yasmeen George \\
Monash University, Melbourne, Australia}

\begin{document}

\maketitle

\begin{abstract}
Test-time reinforcement learning aims to adapt large language models on
unlabeled queries using only self-generated reasoning trajectories. This
setting is attractive when ground-truth labels, executable verifiers, or
trusted reward models are unavailable, but it also makes the learning signal
fragile. Existing self-consistency-based objectives often use the same
query-only rollouts both to define pseudo-rewards and to receive updates,
which can turn unreliable agreement into overconfident supervision. Moreover,
standard policy-gradient objectives apply a trajectory-level advantage to all
tokens, despite the fact that only a subset of tokens is likely to determine
the final answer. We propose \textbf{RCTS}, a reflection-conditioned
teacher--student framework for label-free test-time reasoning adaptation. RCTS
uses a single policy snapshot in two contextual roles: query-only student
rollouts reveal the model's initial behavior, while reflection-conditioned
teacher rollouts provide a structured reference. From the teacher rollouts,
RCTS constructs a teacher-weighted answer distribution that assigns soft
consistency scores to student trajectories. It further introduces Cross-Group Token Divergence to select student tokens that
most differ from the reflection-conditioned teacher distribution. The final
update applies mask-selective GRPO only to selected query-only student tokens,
regularized by a KL anchor to the base policy. Experiments across mathematical reasoning and knowledge-intensive QA show that RCTS consistently improves the frozen models and is competitive with representative label-free test-time adaptation baselines.
\end{abstract}

\section{Introduction}
\label{sec:introduction}

Reinforcement learning with verifiable rewards has become an effective
paradigm for improving the reasoning ability of large language models~\cite{guo2025deepseek,shao2024deepseekmath,yu2025dapo}. However, many deployment-time reasoning problems do
not come with ground-truth labels, executable checkers, or trusted reward
models~\cite{yuan2023revisiting,oh2025understanding,hu2025test}. In these settings, the model is usually used as a fixed inference
engine, even though its own sampled reasoning attempts may contain useful
information for adapting to the current query.

Test-time reinforcement learning (TTRL) provides a natural way to exploit
such information. Given an unlabeled query, the model samples multiple
trajectories, constructs pseudo-rewards from the sampled answers, and updates
itself during inference~\cite{zuo2025ttrl,liu2025ettrl,du2026distribution-DARE-xiaomeng,wei2025unsupervised}. This label-free setting is attractive because it does
not require additional annotation or task-specific verifiers. Yet it also
makes the supervision signal inherently fragile~\cite{khattar2026amplification}. A common strategy is to use
self-consistency: trajectories whose answers match the dominant answer cluster
receive higher rewards~\cite{wu2025spine,chen2024more,majumdar2026generative}. However, this signal is self-referential. The same
query-only rollouts that require correction are also used to define the
pseudo-label. As a result, weak majorities and strong consensus may be treated
similarly, and a large but unreliable answer cluster can induce an
overconfident update. Without a verifier, the objective is not to prove which
answer is correct, but to avoid turning unqualified self-agreement into an
equally strong learning signal.

A second challenge is token-level credit assignment. Standard policy-gradient
objectives assign the same trajectory-level advantage to all tokens in a
reasoning trace, which is often too coarse for long-form reasoning. Many tokens
are stylistic, connective, or nearly determined by the prefix, while only a
subset reflects meaningful reasoning choices. Uniform updates can therefore
amplify boilerplate and dilute the signal on reasoning-relevant regions.
Recent studies suggest that a small subset of high-entropy tokens acts as
\emph{forking points} that steer reasoning toward different paths, motivating
entropy-based updates at locally uncertain positions
~\cite{wang2025beyond80,yang2026self-jindong,wu2025spine}.
While useful for identifying \emph{where} reasoning branches, local uncertainty
does not necessarily reveal \emph{what} problem-specific content deserves
credit. High-entropy positions may reflect generic hesitation, verification, or
transitions, whereas task-relevant deviations may occur in lower-entropy
variables, relations, and intermediate operations. A desirable label-free TTRL
method should therefore determine both which sampled answers deserve support
and which problem-grounded tokens should receive the update.

These challenges suggest that effective label-free test-time adaptation
requires self-supervision that is internal to the model but less
self-referential than rewarding agreement among the same query-only rollouts.
Our key observation is that behavior under reflection provides such a
reference. When prompted to critique and reconsider its sampled attempts, the
same model may alter not only its final answer, but also its use of
problem-specific concepts, relations, and intermediate operations. Comparing
query-only and reflection-conditioned behavior can therefore reveal
cross-context deviations not captured by query-only self-consistency or local
token uncertainty alone. This reflection-conditioned behavior is not an
external teacher or verifier, but serves as a structured reference for deciding
how much to trust an answer and where to apply the update.

We propose \textbf{RCTS} (\textbf{R}eflection-\textbf{C}onditioned
\textbf{T}eacher--\textbf{S}tudent reinforcement learning), a self-supervised
test-time RL framework without ground-truth labels, external verifiers,
auxiliary reward models, or separate teacher networks. RCTS uses a single
frozen policy snapshot in two contextual roles. Query-only rollouts act as
\emph{student} trajectories, while reflection-conditioned rollouts act as a
\emph{teacher} reference that critiques and reconsiders the model's previous
attempts. Thus, the teacher--student distinction is contextual rather than
architectural.
This contextual view enables two complementary forms of pseudo-supervision.
At the answer level, reflection-conditioned teacher rollouts provide soft
support over candidate answers, so student trajectories are rewarded by
teacher support rather than query-only majority voting.
At the token level, RCTS contrasts query-only and reflection-conditioned token
usage to identify student-specific cross-context deviations rather than relying
solely on local uncertainty. It updates only selected student tokens instead of
the full reasoning trace. The teacher therefore provides answer-level support
and a token-level contrastive reference, while optimization remains a label-free
GRPO-style update on query-only student trajectories without directly imitating
teacher outputs.
Our contributions are summarized as follows:
\begin{itemize}
\item We identify two coupled limitations of label-free TTRL:
self-referential answer supervision from query-only rollouts and coarse
trajectory-level credit assignment over reasoning traces.
\item We propose \textbf{RCTS}, a reflection-conditioned teacher--student
framework in which a single policy snapshot plays two contextual roles,
requiring no ground-truth labels, external verifiers, auxiliary reward models,
or separate teacher networks at adaptation time.
\item We introduce two complementary adaptation signals: a teacher-weighted
answer support signal for confidence-aware trajectory supervision, and
\textbf{Cross-Group Token Divergence} (CGTD), which contrasts query-only and
reflection-conditioned token usage to prioritize student-specific deviations
beyond local uncertainty-based token selection.
\end{itemize}
Experiments on mathematical reasoning and knowledge-intensive QA
benchmarks show that RCTS improves frozen models and achieves competitive performance with representative label-free test-time adaptation baselines across multiple
models and metrics.

\begin{figure*}[t]
\centering
\includegraphics[width=1.0\linewidth]{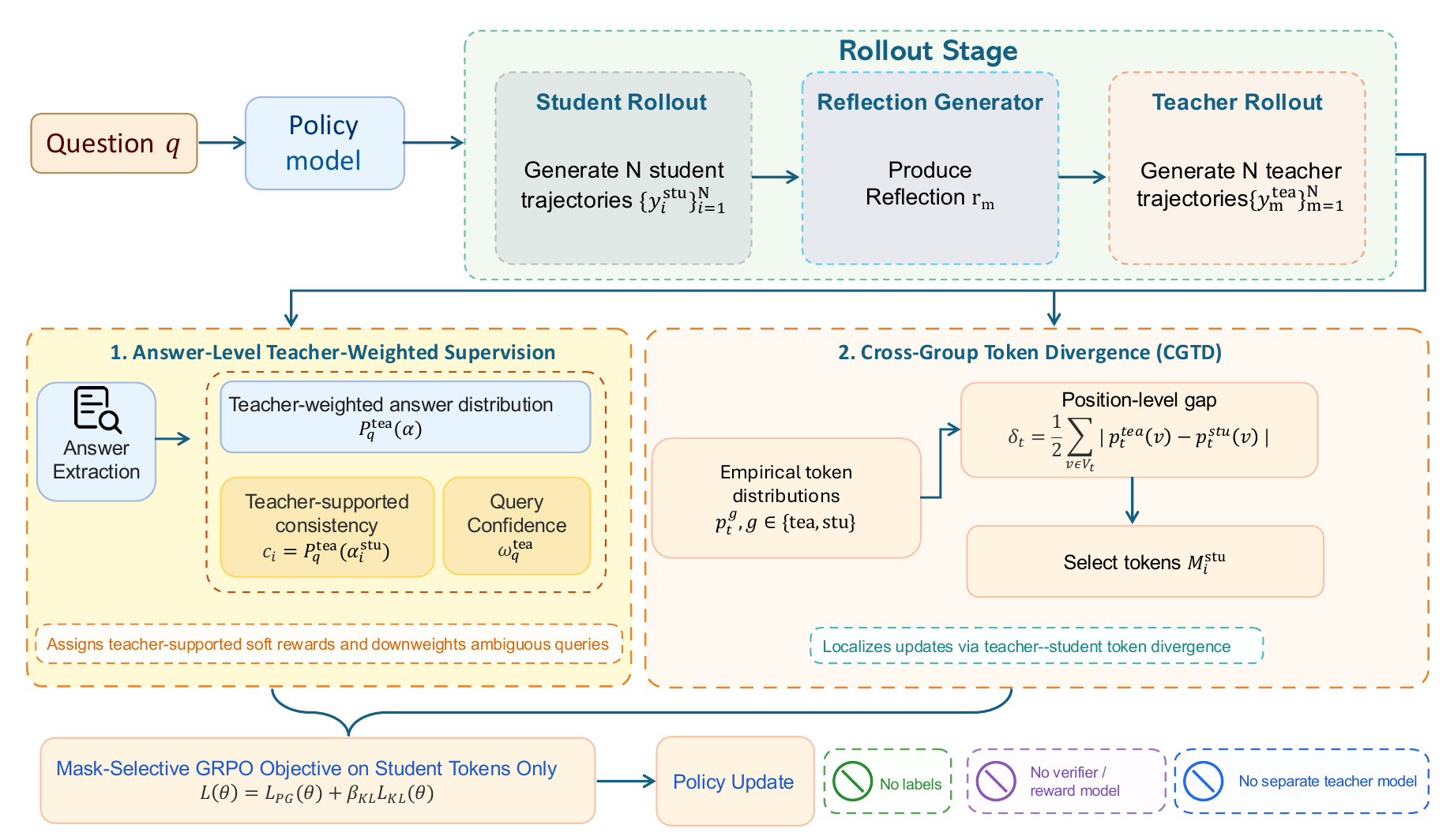}
\caption{
Overview of RCTS. The frozen rollout policy samples query-only student
trajectories, generates reflections, and then produces reflection-conditioned
teacher trajectories. The teacher group provides teacher-weighted answer
support and query-level confidence, while CGTD selects student-specific
deviation tokens by contrasting student and teacher token distributions. RCTS
then performs mask-selective GRPO only on selected query-only student tokens.
}
\label{fig:overview-method}
\end{figure*}

\section{Related Work}
\label{sec:related}

\noindent\textbf{Label-Free Adaptation and Test-Time Reinforcement Learning.}
Label-free adaptation derives proxy supervision from model predictions,
including entropy, perturbation consistency, and sample agreement
~\cite{hosseini2025cg,agarwal2025unreasonable,zhao2025learning,
singh2025ttrv,wang2026test,yang2026ttcs}. These signals avoid labels and task-specific verifiers but remain vulnerable
to uncertainty and miscalibration.
For reasoning tasks, TTRL derives pseudo-rewards from sampled trajectories.
TTRL uses majority-vote self-consistency~\cite{zuo2025ttrl}, while subsequent
methods incorporate response entropy, distribution-aware rewards, multimodal
policy optimization, or embedding-based novelty
~\cite{liu2025ettrl,du2026distribution-DARE-xiaomeng,
wei2025unsupervised,zhou2025evolving}. Other approaches introduce external
teachers, judges, or synthetic curricula
~\cite{jayalath2025compute,yang2026ttcs}. SCRL and SPINE further address noisy
consensus and coarse credit assignment through selective pseudo-labeling or
token-selective optimization~\cite{yan2026if-mv,wu2025spine}.
RCTS differs by using the same policy snapshot in two contextual roles:
query-only student rollouts receive updates, while reflection-conditioned
teacher rollouts provide both teacher-weighted answer support and a token-level
contrastive reference.

\noindent\textbf{On-Policy Distillation and Feedback-Conditioned
Self-Improvement.}
On-policy distillation samples student trajectories and queries a teacher on
visited states, reducing distribution mismatch relative to distillation on
fixed teacher- or human-generated sequences
~\cite{agarwal2024policy-4,fu2026revisiting-37}. Recent reasoning-oriented
variants use stronger teachers, reference solutions, verifier feedback,
demonstrations, auxiliary context, or privileged information
~\cite{xiao2026mimo-6,zhao2026self-7,hubotter2026reinforcement-8,
shenfeld2026self-38,ye2026policy-39,sang2026policy-40,
penaloza2026privileged-41}.
A related line learns from critique, reflection, revision, or failed attempts
~\cite{zelikman2022star-221,madaan2023self-222,shinn2023reflexion-223,
shi2026experiential-erl,zhang2025agent-224}. These signals have been used to
distill feedback-conditioned teacher policies, construct denser
teacher--student discrepancies, or generate targeted test-time curricula
~\cite{hubotter2026reinforcement-8,song2026expanding,
zhang2026reinforcement,yang2026self-jindong,he2026ttsr,yang2026ttcs}.
However, they often rely on privileged information, verifiable feedback, or
the quality of synthesized questions.
RCTS instead uses reflection-conditioned behavior from the same frozen policy
as a label-free contextual reference. It neither directly imitates teacher
trajectories nor matches their full token distribution, but uses
teacher-weighted answer supervision and CGTD for mask-selective GRPO.

\section{Method}
\label{sec:method}

We present RCTS, a self-supervised test-time reinforcement learning framework
for label-free reasoning adaptation. As illustrated in
Fig.~\ref{fig:overview-method}, RCTS uses a single policy snapshot in two
contextual roles: query-only student rollouts provide the trajectories to be
updated, while reflection-conditioned teacher rollouts provide answer-level
support and a token-level contrastive reference. The resulting update combines
teacher-weighted answer supervision with CGTD-based token masking, and applies
a GRPO-style objective only to selected query-only student tokens.

At the beginning of each test-time update, we set
$\theta_{\mathrm{old}}\leftarrow\theta$ and use the frozen rollout policy
$\policy_{\theta_{\mathrm{old}}}$ to generate all rollout-dependent signals.
These signals are detached from the optimization graph. The current policy
$\policy_\theta$ is then updated with the fixed teacher-supported rewards and
CGTD masks, while $\policy_{\base}$ denotes the frozen pre-adaptation policy
used only for KL regularization. This follows the standard PPO/GRPO-style
protocol in which rollouts are collected before the optimization step.

\subsection{Reflection-Conditioned Teacher Rollouts}
\label{sec:rcts_rollout}

Let $\dataset$ be the unlabeled test distribution. For each query
$q\sim\dataset$, RCTS first samples a query-only student group
$\mathcal{Y}_q^\stu=\{y_i^\stu\}_{i=1}^{N}$ from the frozen rollout policy:
\begin{equation}
    y_i^\stu
    \sim
    \policy_{\theta_{\mathrm{old}}}(\cdot\mid q),
\end{equation}
and extracts the corresponding answers
$\alpha_i^\stu=\Ans(y_i^\stu)$.
RCTS then queries the same frozen policy under a reflection prompt to obtain
$N$ diagnostic reflections:
\begin{equation}
    \mathcal{R}_q
    =
    \{r_m\}_{m=1}^{N}
    =
    \operatorname{Reflect}_{\theta_{\mathrm{old}}}^{(N)}
    (q,\mathcal{Y}_q^\stu).
\end{equation}
Here, $\operatorname{Reflect}_{\theta_{\mathrm{old}}}^{(N)}$ denotes a batched
reflection call that takes the query and the sampled student group as input and
returns $N$ reflection strings. These reflections critique the student
rollouts and provide reasoning guidance rather than final answers (see appendix~B). They are
used only as prompt-side feedback and are not optimized by the RCTS objective.

Conditioned on these reflections, RCTS samples a reflection-conditioned
teacher group $\mathcal{Y}_q^\tea=\{y_m^\tea\}_{m=1}^{N}$:
\begin{equation}
    y_m^\tea
    \sim
    \policy_{\theta_{\mathrm{old}}}(\cdot\mid q,r_m),
\end{equation}
with extracted answers $\alpha_m^\tea=\Ans(y_m^\tea)$. The student and teacher
groups are generated by the same policy snapshot and differ only in their
prompt contexts: student rollouts are sampled from the plain query, whereas
teacher rollouts are sampled from reflection-conditioned queries. 
Each teacher trajectory is scored by its length-normalized generation
log-probability:
\begin{equation}
    s_m
    =
    \frac{1}{T_m^\tea}
    \sum_{t=1}^{T_m^\tea}
    \log
    \policy_{\theta_{\mathrm{old}}}
    \bigl(
        y_{m,t}^\tea
        \mid
        q,r_m,y_{m,<t}^\tea
    \bigr).
\label{eq:teacher_score}
\end{equation}
This score provides a lightweight confidence estimate from the frozen decoder
while reducing the short-answer bias of raw sequence log-probability. We
convert these scores into normalized teacher weights:
\begin{equation}
    \lambda_m
    =
    \frac{\exp(s_m)}
    {\sum_{j=1}^{N}\exp(s_j)}.
\label{eq:teacher_weight}
\end{equation}
The resulting weights are used only to aggregate teacher answers into a soft
pseudo-label distribution; teacher trajectories themselves are not directly
optimized.

\subsection{Reflection-Conditioned Weighted Pseudo-Labeling}
\label{sec:rcts_pseudo_label}

RCTS uses the reflection-conditioned teacher group to construct a soft
answer-level supervision signal for the query-only student group. The teacher
group is not assumed to be an oracle. Instead, it provides a weighted answer
distribution that reflects how strongly each candidate answer is supported
under reflection-conditioned contexts.
Given the teacher weights $\{\lambda_m\}_{m=1}^{N}$, we define the
teacher-weighted answer distribution as
\begin{equation}
    P_q^\tea(\alpha)
    =
    \sum_{m=1}^{N}
    \lambda_m
    \mathbf{1}[\alpha_m^\tea=\alpha],
\label{eq:teacher_answer_dist}
\end{equation}
where $\alpha_m^\tea=\Ans(y_m^\tea)$. This distribution serves as a soft
pseudo-label over answers. Rather than assigning a binary label based on a single top answer, RCTS assigns
each student trajectory a teacher-supported consistency score according to the
teacher-weighted support for its extracted answer.
For each student trajectory $y_i^\stu$, we define its teacher-supported
consistency as
\begin{equation}
    c_i
    =
    P_q^\tea(\alpha_i^\stu),
\label{eq:teacher_supported_consistency}
\end{equation}
where $\alpha_i^\stu=\Ans(y_i^\stu)$. Thus, $c_i$ measures how strongly the teacher distribution supports the answer produced by
student trajectory $i$, rather than agreement within the student group itself.

To estimate the reliability of the teacher distribution, we compute a
query-level teacher confidence weight. Let
$P_q^{\tea,(1)} \ge P_q^{\tea,(2)} \ge \cdots$ be the sorted nonzero values of
$P_q^\tea(\alpha)$ over distinct teacher answers, with
$P_q^{\tea,(2)}=0$ if only one distinct answer appears. We define
\begin{align}
H(P_q^\tea)
&=
-\sum_{\alpha}
P_q^\tea(\alpha)
\log P_q^\tea(\alpha),
\label{eq:teacher_entropy}
\\
\omega_q^\tea
&=
\frac{1}{2}
\Bigg[
P_q^{\tea,(1)}
-
P_q^{\tea,(2)}
+
1
-
\frac{H(P_q^\tea)}{\log N}
\Bigg].
\label{eq:teacher_confidence}
\end{align}
The first term measures the margin between the two most supported teacher
answers, while the second term measures the concentration of the teacher
answer distribution. The confidence $\omega_q^\tea$ is therefore high when the
teacher group provides a concentrated and well-separated answer distribution,
and low when teacher answers remain diffuse.
We refer to the pair $(c_i,\omega_q^\tea)$ as the teacher-weighted
student supervision signal.

\subsection{Cross-Group Token Divergence}
\label{sec:cgtd}

The teacher-supported consistency score in
Eq.~\ref{eq:teacher_supported_consistency} provides answer-level supervision
for each student trajectory, but it does not specify which tokens within the
trajectory should receive updates. RCTS therefore introduces CGTD to select realized student tokens
whose empirical usage differs most from the reflection-conditioned teacher
group. The teacher group serves as a contrastive reference for measuring
token-level deviation, rather than as a token-level imitation target. The
policy update is still applied only to query-only student tokens through a
GRPO-style objective.

For each response position $t$, let $\mathcal{V}_t$ be the union of observed
student and teacher tokens at that position, with tokens after EOS ignored.
For $g\in\{\stu,\tea\}$, let $n_t^g(v)$ be the number of trajectories in group
$g$ whose observed token at position $t$ equals $v$. We estimate the
Laplace-smoothed empirical token distribution as
\begin{equation}
    p_t^g(v)
    =
    \frac{
        n_t^g(v)+\eta_{\mathrm{sm}}
    }{
        \sum_{u\in\mathcal{V}_t} n_t^g(u)
        +
        \eta_{\mathrm{sm}}|\mathcal{V}_t|
    },
    \qquad
    g\in\{\stu,\tea\},\; v\in\mathcal{V}_t ,
\label{eq:token_dist}
\end{equation}
where $\eta_{\mathrm{sm}}>0$ is the smoothing constant. This position-wise
statistic does not require matching semantic reasoning steps across
trajectories; it only uses absolute response positions as a lightweight
coordinate system for identifying where reflection conditioning induces
systematic distributional shifts.

We measure the position-level student--teacher gap by total variation:
\begin{equation}
    \delta_t
    =
    \frac{1}{2}
    \sum_{v\in\mathcal{V}_t}
    \left|
        p_t^\tea(v)-p_t^\stu(v)
    \right|.
\label{eq:tv_gap}
\end{equation}
A large $\delta_t$ indicates that the query-only student group and the
reflection-conditioned teacher group use substantially different tokens at
position $t$.
For each realized student token, CGTD combines this position-level gap with
the token's student-specificity:
\begin{equation}
    S_{i,t}^\stu
    =
    \delta_t
    \left[
        \log p_t^\stu(y_{i,t}^\stu)
        -
        \log p_t^\tea(y_{i,t}^\stu)
    \right]_+,
\label{eq:student_cgtd}
\end{equation}
where $[x]_+=\max(x,0)$. This score is large when a realized student token
appears at a position with strong student--teacher divergence and is more
characteristic of the query-only student group than of the teacher group.
Thus, CGTD prioritizes student-specific cross-context deviation tokens;
whether these selected tokens are reinforced or suppressed is determined later by the trajectory advantage in Eq.~\ref{eq:grpo_advantage}.

For each student trajectory, RCTS selects only high-scoring positive CGTD
positions. Let
\begin{equation}
    \mathcal{P}_i
    =
    \{t \in \{1,\ldots,T_i^\stu\}: S_{i,t}^\stu > 0\}.
\label{eq:positive_cgtd_set}
\end{equation}
We set $K_i=\lceil k|\mathcal{P}_i|\rceil$ and define
$\mathcal{M}_i^\stu$ as the $K_i$ positions in $\mathcal{P}_i$ with the
largest CGTD scores. If $\mathcal{P}_i=\emptyset$, then
$\mathcal{M}_i^\stu=\emptyset$. We use $k=0.2$ following~\cite{wang2025beyond80}.

\subsection{Mask-Selective GRPO Objective}
\label{sec:objective}

Given the teacher-supported consistency scores and CGTD masks, RCTS updates
only the query-only student trajectories. For each query $q$, we first
normalize the student consistency scores $\{c_i\}_{i=1}^{N}$ within the
student group and then apply the query-level teacher confidence as an outer
reliability weight:
\begin{equation}
    A_i^\stu
    =
    \omega_q^\tea
    \frac{
        c_i-\mu_q^c
    }{
        \sigma_q^c+\epsilon_{\mathrm{adv}}
    },
    \qquad
    \mu_q^c
    =
    \frac{1}{N}
    \sum_{j=1}^{N}
    c_j ,
\label{eq:grpo_advantage}
\end{equation}
where $\sigma_q^c$ is the standard deviation of
$\{c_j\}_{j=1}^{N}$ and $\epsilon_{\mathrm{adv}}$ is a small constant for
numerical stability. Applying $\omega_q^\tea$ after group normalization
prevents the query-level confidence from being canceled by GRPO
standardization, allowing diffuse teacher distributions to attenuate the
test-time update.
For each selected student token, we define the old-policy
likelihood ratio under the query-only context:
\begin{equation}
    \rho_{i,t}^\stu(\theta)
    =
    \frac{
        \policy_\theta
        (y_{i,t}^\stu\mid q,y_{i,<t}^\stu)
    }{
        \policy_{\theta_{\mathrm{old}}}
        (y_{i,t}^\stu\mid q,y_{i,<t}^\stu)
    } .
\label{eq:likelihood_ratio}
\end{equation}

We first define the token-level clipped surrogate as
\begin{equation}
\begin{aligned}
\ell_{i,t}^{\PG}(\theta)
&=
\min\Bigl\{
\rho_{i,t}^\stu(\theta)A_i^\stu,
\\[-2pt]
&\qquad
\clip\bigl(
\rho_{i,t}^\stu(\theta),
1-\varepsilon_{\mathrm{low}},
1+\varepsilon_{\mathrm{up}}
\bigr)A_i^\stu
\Bigr\}.
\end{aligned}
\label{eq:pg_surrogate}
\end{equation}

The selective policy-gradient loss is
\begin{align}
\Loss_{\PG}(\theta)
&=
-\mathbb{E}_{q\sim\mathcal{D}}
\left[
\frac{1}{N}
\sum_{i=1}^{N}
\frac{
\displaystyle
\sum_{t\in\mathcal{M}_i^\stu}
\ell_{i,t}^{\PG}(\theta)
}{
|\mathcal{M}_i^\stu|
+
\epsilon_{\mathrm{mask}}
}
\right].
\label{eq:rcts_pg}
\end{align}
where $\epsilon_{\mathrm{mask}}$ is a small constant used only to avoid
division by zero. The mask-size normalization first averages over selected
tokens within each trajectory and then averages over trajectories, preventing
trajectories with more selected tokens from dominating the update. If
$\mathcal{M}_i^\stu$ is empty, the trajectory contributes no policy-gradient
term.

To constrain test-time updates, RCTS applies a non-negative
sampled KL penalty to the selected student positions.
Let $s_{i,t}=(q,y_{i,<t}^\stu)$ denote the token-level
generation state. We define
\begin{equation}
\begin{aligned}
\widehat d_{i,t}^{\KL}(\theta)
&=
r_{i,t}^{\base}
-
\log r_{i,t}^{\base}
-1,
\\
r_{i,t}^{\base}
&=
\frac{
\policy_{\base}(y_{i,t}^\stu\mid s_{i,t})
}{
\policy_{\theta}(y_{i,t}^\stu\mid s_{i,t})
}.
\end{aligned}
\label{eq:sampled_kl_penalty}
\end{equation}

The masked KL regularization loss is
\begin{align}
\Loss_{\KL}(\theta)
&=
\mathbb{E}_{q\sim\mathcal{D}}
\left[
\frac{1}{N}
\sum_{i=1}^{N}
\frac{
\displaystyle
\sum_{t\in\mathcal{M}_i^\stu}
\widehat d_{i,t}^{\KL}(\theta)
}{
|\mathcal{M}_i^\stu|
+
\epsilon_{\mathrm{mask}}
}
\right].
\label{eq:masked_kl}
\end{align}

The final objective is
\begin{equation}
    \Loss(\theta)
    =
    \Loss_{\PG}(\theta)
    +
    \beta_{\KL}
    \Loss_{\KL}(\theta),
\label{eq:rcts_objective}
\end{equation}
where $\beta_{\KL}$ controls the strength of the KL regularization.

Overall, the teacher-supported consistency score determines the relative
preference among student trajectories, the teacher confidence weight controls
the query-level update magnitude, and CGTD determines where the update is
applied. Thus, RCTS performs clipped, mask-selective GRPO on query-only student
trajectories without using teacher tokens as supervised targets. Algorithm~1 (See Appendix~A) summarizes the complete RCTS test-time update.

\begin{table*}[!t]
\centering
\resizebox{.98\linewidth}{!}{
\begin{tabular}{l|ccc|ccc|ccc|ccc}
\toprule
\multirow{2}{*}{\textbf{Name}} 
& \multicolumn{3}{c|}{\textbf{MedQA}} 
& \multicolumn{3}{c|}{\textbf{MMLU-Hard}} 
& \multicolumn{3}{c|}{\textbf{AMC23}} 
& \multicolumn{3}{c}{\textbf{AIME24}} \\
\cmidrule(lr){2-4}
\cmidrule(lr){5-7}
\cmidrule(lr){8-10}
\cmidrule(lr){11-13}
& \textbf{P@1} & \textbf{P@8} & \textbf{Maj@8} 
& \textbf{P@1} & \textbf{P@8} & \textbf{Maj@8}
& \textbf{P@1} & \textbf{P@8} & \textbf{Maj@8}
& \textbf{P@1} & \textbf{P@8} & \textbf{Maj@8} \\
\midrule

\textbf{Base Model} & \multicolumn{12}{c}{\textbf{Qwen3-4B-Instruct}} \\
\midrule

No adaptation 
& $72.40$ & $86.40$ & $74.00$ 
& $24.66$ & $45.21$ & $21.92$ 
& $65.00$ & $80.00$ & $80.00$ 
& $23.33$ & $33.33$ & $30.00$ \\

w/ TTRL 
& $75.80$ & $87.60$ & $76.40$ 
& $28.76$ & $52.05$ & $27.40$ 
& $70.00$ & $85.00$ & $85.00$ 
& $33.33$ & $50.00$ & $\underline{46.67}$ \\

w/ SPINE 
& $76.60$ & $\underline{87.80}$ & $76.40$ 
& $30.14$ & $49.31$ & $24.66$ 
& $80.00$ & $\underline{90.00}$ & $90.00$ 
& $33.33$ & $50.00$ & $\underline{46.67}$ \\

w/ DARE 
& $75.00$ & $\underline{87.80}$ & $76.60$ 
& $31.50$ & $47.94$ & $27.40$ 
& $80.00$ & $\underline{90.00}$ & $90.00$ 
& $\underline{36.67}$ & $50.00$ & $\underline{46.67}$ \\

w/ \method{}
& $\underline{77.20}$ & $\underline{87.80}$ & $\underline{77.20}$ 
& $\underline{32.88}$ & $\underline{53.42}$ & $\underline{30.14}$ 
& $\underline{82.50}$ & $\textbf{95.00}$ & $\underline{92.50}$ 
& $\textbf{40.00}$ & $\underline{53.33}$ & $\underline{46.67}$ \\

w/ \method{}$^\dagger$
& $\textbf{77.60}$ & $\textbf{88.20}$ & $\textbf{79.00}$ 
& $\textbf{35.62}$ & $\textbf{54.79}$ & $\textbf{34.25}$ 
& $\textbf{85.00}$ & $\textbf{95.00}$ & $\textbf{95.00}$ 
& $\textbf{40.00}$ & $\textbf{60.00}$ & $\textbf{56.67}$ \\

\midrule

\textbf{Base Model} & \multicolumn{12}{c}{\textbf{Llama-3.2-3B-Instruct}} \\
\midrule

No adaptation 
& $54.60$ & $88.40$ & $61.40$ 
& $15.06$ & $38.35$ & $10.95$ 
& $22.50$ & $57.50$ & $35.00$ 
& $6.67$ & $23.33$ & $13.33$ \\

w/ TTRL 
& $61.60$ & $90.20$ & $60.60$ 
& $21.92$ & $58.90$ & $13.69$ 
& $\underline{32.50}$ & $\underline{67.50}$ & $40.00$ 
& $\underline{13.33}$ & $\underline{30.00}$ & $\textbf{20.00}$ \\

w/ SPINE 
& $\underline{62.60}$ & $\underline{90.60}$ & $65.20$ 
& $23.28$ & $\underline{61.64}$ & $15.07$ 
& $\underline{32.50}$ & $\underline{67.50}$ & $\underline{45.00}$ 
& $\underline{13.33}$ & $\textbf{33.33}$ & $\underline{16.67}$ \\

w/ DARE 
& $61.40$ & $\underline{90.60}$ & $66.20$ 
& $24.66$ & $\textbf{63.01}$ & $13.69$ 
& $\underline{32.50}$ & $\textbf{70.00}$ & $40.00$ 
& $\textbf{16.67}$ & $\underline{30.00}$ & $\underline{16.67}$ \\

w/ \method{}
& $\textbf{65.80}$ & $\textbf{91.20}$ & $\textbf{69.00}$ 
& $\underline{26.02}$ & $\textbf{63.01}$ & $\underline{17.80}$ 
& $\textbf{37.50}$ & $\textbf{70.00}$ & $\textbf{47.50}$ 
& $\textbf{16.67}$ & $\underline{30.00}$ & $\textbf{20.00}$ \\

w/ \method{}$^\dagger$
& $\textbf{65.80}$ & $\textbf{91.20}$ & $\underline{66.40}$ 
& $\textbf{27.40}$ & $\textbf{63.01}$ & $\textbf{20.54}$ 
& $\textbf{37.50}$ & $\textbf{70.00}$ & $\textbf{47.50}$ 
& $\textbf{16.67}$ & $\textbf{33.33}$ & $\textbf{20.00}$ \\

\bottomrule
\end{tabular}}
\caption{
Comparison with label-free test-time adaptation methods.
Within each base-model block, best and second-best results are marked in
\textbf{bold} and \underline{underline}.
For \method{}, $^\dagger$ indicates reflection-conditioned teacher-side inference.
}
\label{tab:main_results}
\end{table*}

\section{Experiments}
\label{sec:experiments}
 
\subsection{Setup}
 
\paragraph{Models.}
We evaluate RCTS on two instruction-tuned language models from different
families: \textbf{Qwen3-4B-Instruct}~\cite{yang2025qwen3}, using the
Qwen3-4B-Instruct-2507 checkpoint, and
\textbf{Llama-3.2-3B-Instruct}~\cite{grattafiori2024llama}. Both are publicly released 3--4B instruction-tuned checkpoints used without
additional fine-tuning.
 
\paragraph{Benchmarks.}
We evaluate across four benchmarks spanning mathematical reasoning and
knowledge-intensive QA:
\textbf{AIME24}~\cite{hendrycks2021measuring}, a competition-level mathematics benchmark;
\textbf{AMC23}~\cite{hendrycks2021measuring}, a high-school competition mathematics
benchmark;
\textbf{MedQA}~\cite{jin2021medqa}, a medical licensing examination QA dataset;
and \textbf{MMLU-Hard}, the hard medical MMLU~\cite{hendrycks2020mmlu}
subset curated by MedAgentsBench~\cite{tang2025medagentsbench}.

\paragraph{Baselines and Metrics.}
We compare against the frozen model, TTRL~\cite{zuo2025ttrl} with
majority-vote pseudo-rewards, SPINE~\cite{wu2025spine} with entropy-based
token selection, and DARE~\cite{du2026distribution-DARE-xiaomeng} with
distribution-aware rewards.
We report \textbf{P@1}, first-sample accuracy; \textbf{P@8}, the fraction of
problems solved by at least one of eight samples; and \textbf{Maj@8},
majority-vote accuracy over eight samples.

\paragraph{Implementation details.}
Unless otherwise specified, we sample $N\!=\!8$ trajectories per query for both
student and teacher rollouts, use a token-selection ratio of $k\!=\!20\%$,
set $\beta_{\mathrm{KL}}\!=\!0.001$, use a learning rate of
$1\!\times\!10^{-6}$, and run $200$ adaptation steps.
After adaptation, we report two inference modes: \method{} uses the query-only
student-side context, while \method{}$^\dagger$ uses the same adapted policy
under the reflection-conditioned teacher-side context. All hyperparameters are
fixed across benchmarks and models unless otherwise noted.

We extract final answers from the last boxed span. Math answers are graded with MathD-style normalization and symbolic equivalence checks via \texttt{sympy}, while multiple-choice tasks require a single boxed option letter (see Appendix~D). Majority-based pseudo-rewards use exact agreement among extracted answers; normalization and equivalence checks are used only for final evaluation. For all tasks, we set the maximum output length to $4096$ tokens and keep sampling parameters and stopping criteria identical across methods. For efficiency, the reflection prompt contains the query and only the last 1024 tokens of each student trajectory. 

All runs are conducted on
$8\times$NVIDIA H200 141GB GPUs. For fair comparison, all experiments are
conducted using the verl framework~\cite{sheng2024hybridflow-verl} under a
unified configuration. Except for the hyperparameters specific to our method,
all other training settings are kept identical across experiments. Detailed
configurations are provided in Appendix~C.

\begin{table}[!t]
\centering
\resizebox{0.8\linewidth}{!}{
\begin{tabular}{l|ccc|ccc}
\toprule
\multirow{2}{*}{\textbf{Name}}
& \multicolumn{3}{c|}{\textbf{MMLU-Hard}}
& \multicolumn{3}{c}{\textbf{AIME24}} \\
\cmidrule(lr){2-4}
\cmidrule(lr){5-7}
& \textbf{P@1} & \textbf{P@8} & \textbf{Maj@8}
& \textbf{P@1} & \textbf{P@8} & \textbf{Maj@8} \\
\midrule

Zero-shot
& $24.66$ & $45.21$ & $21.92$
& $23.33$ & $33.33$ & $30.00$ \\

w/ Reflection
& $26.02$ & $52.05$ & $28.76$
& $20.00$ & $36.67$ & $33.33$ \\

w/ TWS
& $28.76$ & $53.42$ & $26.02$
& $36.67$ & $50.00$ & $46.67$ \\

w/ TWS + TopK
& $30.14$ & $52.05$ & $26.02$
& $36.67$ & $50.00$ & $46.67$ \\

w/ TWS + CGTD
& $32.88$ & $53.42$ & $30.14$
& $40.00$ & $53.33$ & $46.67$ \\

w/ TWS + CGTD$^\dagger$
& $\textbf{35.62}$ & $\textbf{54.79}$ & $\textbf{34.25}$
& $\textbf{40.00}$ & $\textbf{60.00}$ & $\textbf{56.67}$ \\

\bottomrule
\end{tabular}}
\caption{
Ablation on MMLU-Hard and AIME24 using Qwen3-4B-Instruct.
TWS: teacher-weighted supervision; TopK: entropy-based selection. Full results are in Appendix~F.
}
\label{tab:ablation}
\end{table}

\subsection{Results}
\textbf{Main Results.} Table~\ref{tab:main_results} compares RCTS with representative
label-free test-time adaptation methods across four benchmarks
and two model families. We first consider query-only RCTS, which
uses the same inference context as the baselines. Across both
models, RCTS improves over the frozen policy and generally matches
or exceeds the strongest non-RCTS method. On Qwen3-4B-Instruct,
the clearest gains appear on MMLU-Hard and AMC23, while improvements
on MedQA are smaller. RCTS also achieves the highest observed
P@1 and P@8 on AIME24, although the P@1 gain corresponds to
only one additional correct problem and should be interpreted
cautiously.
A similar pattern holds for Llama-3.2-3B-Instruct, with consistent P@1 gains on MedQA, MMLU-Hard, and AMC23. RCTS$^\dagger$ adds reflection-conditioned context at inference and is therefore not a prompt-matched comparison. It often improves majority-vote accuracy, particularly for Qwen3-4B-Instruct, but not in every setting; we report it as a complementary inference mode. Appendix~E presents an example in which reflection corrects an initially misinterpreted objective.

\begin{wraptable}{r}{0.46\columnwidth}
\vspace{-8pt}
\centering
\small
\setlength{\tabcolsep}{3pt}
\renewcommand{\arraystretch}{0.95}
\begin{tabular}{lccc}
\toprule
Model / Method & P@1 & P@8 & Maj@8 \\
\midrule
Qwen3-1.7B & 13.69 & 36.98 & 15.06 \\
w/ TTRL & 20.54 & 43.83 & 16.43 \\
w/ RCTS & 23.28 & 45.21 & 19.17 \\
w/ RCTS$^\dagger$ & 24.66 & 49.31 & 23.28 \\
\midrule
Qwen3-8B & 26.02 & 46.57 & 21.92 \\
w/ TTRL & 28.76 & 49.31 & 27.40 \\
w/ RCTS & 32.88 & 53.42 & 30.14 \\
w/ RCTS$^\dagger$ & 32.88 & 56.16 & 30.14 \\
\bottomrule
\end{tabular}

\caption{Qwen3 variants on MMLU-Hard.}
\label{tab:qwen_variants}
\vspace{-12pt}
\end{wraptable}

\textbf{Ablation Study.}
Table~\ref{tab:ablation} evaluates the main components of RCTS on
MMLU-Hard and AIME24. Reflection-only prompting improves most metrics,
but decreases AIME24 P@1, suggesting that reflection alone is not
uniformly beneficial. Adding teacher-weighted supervision (TWS)
produces clear gains over the zero-shot model, supporting the use
of reflection-conditioned teacher answers as an answer-level
pseudo-supervision signal.
Compared with entropy-based TopK selection, CGTD improves all three MMLU-Hard metrics and AIME24 P@1 and P@8, while matching AIME24 Maj@8.
Reflection-conditioned inference further improves most
results. Overall, the ablation supports the complementary roles of
TWS for trajectory supervision and CGTD for selective token updates.

\begin{table}[h]
\centering
\small
\setlength{\tabcolsep}{3.5pt}
\begin{tabular}{@{}llccc@{}}
\toprule
Dataset & Method & P@1 & P@8 & Maj@8 \\
\midrule
\multirow{2}{*}{MMLU-Hard}
& DARE
& $31.04\pm2.09$
& $49.77\pm2.09$
& $26.94\pm2.09$ \\
& \textbf{RCTS}
& $\mathbf{32.88\pm1.37}$
& $\mathbf{53.42\pm1.37}$
& $\mathbf{29.68\pm0.80}$ \\
\midrule
\multirow{2}{*}{AIME24}
& DARE
& $36.67\pm3.34$
& $50.00\pm3.33$
& $46.67\pm3.34$ \\
& \textbf{RCTS}
& $\mathbf{38.89\pm1.92}$
& $\mathbf{54.44\pm1.93}$
& $\mathbf{48.89\pm1.92}$ \\
\bottomrule
\end{tabular}
\caption{Run-to-run robustness on MMLU-Hard and AIME24 using
Qwen3-4B-Instruct. Results are mean $\pm$ standard deviation over
three independent test-time adaptation runs.}
\label{tab:run_stability}
\end{table}

\begin{table}[t]
\centering
\small
\setlength{\tabcolsep}{3.5pt}
\begin{tabular}{@{}llccc@{}}
\toprule
Dataset & Method & Sampling Configuration & P@1 & Maj@8 \\
\midrule
\multirow{3}{*}{MMLU-Hard}
& DARE & $N=8$
& 31.50 & 27.40 \\
& DARE & $N=24$
& 30.14 & 27.40 \\
& \textbf{RCTS}
& $8_{\mathrm{stu}}+1_{\mathrm{refl}}+8_{\mathrm{tea}}$
& \textbf{32.88} & \textbf{30.14} \\
\midrule
\multirow{3}{*}{AMC23}
& DARE & $N=8$
& 80.00 & 90.00 \\
& DARE & $N=24$
& 80.00 & \textbf{92.50} \\
& \textbf{RCTS}
& $8_{\mathrm{stu}}+1_{\mathrm{refl}}+8_{\mathrm{tea}}$
& \textbf{82.50} & \textbf{92.50} \\
\bottomrule
\end{tabular}
\caption{Large-rollout comparison on MMLU-Hard and AMC23 using
Qwen3-4B-Instruct. DARE uses 8 or 24 query-only rollouts, while
RCTS uses 8 student rollouts, one batched reflection generation,
and 8 teacher rollouts. }
\label{tab:rollout_control}
\end{table}

\subsection{Robustness and Sampling Controls}
\textbf{Model robustness.}
Table~\ref{tab:qwen_variants} extends MMLU-Hard evaluation to
Qwen3-1.7B and Qwen3-8B. We use these variants as a checkpoint
robustness test rather than a scaling study. RCTS improves over the
frozen models and TTRL, with further gains under reflection-conditioned
inference, suggesting that the effect is not specific to the 4B checkpoint.

\textbf{Run-to-run robustness.}
We repeat DARE and RCTS over three independent test-time adaptation
runs on MMLU-Hard and AIME24 using Qwen3-4B-Instruct. As shown in
Table~\ref{tab:run_stability}, RCTS achieves higher mean performance
and lower standard deviation than DARE on all reported metrics.
The AIME24 differences should nevertheless be interpreted cautiously
given its small test set.

\textbf{Large-rollout control.}
To test whether the gains of RCTS can be attributed to
additional sampling, we increase the DARE rollout group from $N=8$
to $N=24$. As shown in Table~\ref{tab:rollout_control}, the larger
query-only group does not improve either reported MMLU-Hard metric and
improves only Maj@8 on AMC23. RCTS remains stronger in P@1 on both
benchmarks and in Maj@8 on MMLU-Hard, suggesting that simply increasing
query-only rollouts is insufficient to reproduce its gains.
\textbf{Qualitative Token Analysis.}
Appendix~\ref{app:cgtd_diagnostic} compares Random, entropy TopK, and CGTD
on the same AMC23 trajectory. Entropy TopK emphasizes uncertain verification
and transition spans, whereas CGTD selects lower-entropy, problem-specific
relations and transformations.

\section{Limitations and Conclusion}
\label{sec:conclusion}

RCTS has several limitations. Its adaptation quality depends on the quality
and diversity of self-generated rollouts. When both query-only student
rollouts and reflection-conditioned teacher rollouts collapse to the same
incorrect reasoning pattern, the teacher-weighted answer distribution may
become confidently wrong rather than corrective. In addition, CGTD provides a
cross-context distributional signal rather than explicit semantic-step
alignment, and therefore does not guarantee causal localization of the
reasoning steps that determine the final answer. Future work may improve
reliability and efficiency through adaptive sampling, stronger reflection
mechanisms, explicit semantic-step alignment, and cost-aware adaptation
schedules.

Despite these limitations, RCTS provides a practical framework for label-free
test-time RL by combining reflection-conditioned answer supervision with
cross-context token selection in a single policy. Across mathematical reasoning
and knowledge-intensive QA tasks, RCTS improves frozen models and remains
competitive with representative label-free adaptation baselines. Our qualitative
analysis further suggests that CGTD captures information distinct from local
predictive uncertainty.

\subsection*{AI use statement}

In this work, we used generative AI tools to assist with language editing and
polishing, including improving grammar, clarity, and presentation of
author-written text. We also used generative AI tools to support literature
search and discovery of potentially relevant prior work. All suggested
references were independently checked against the original sources before being
included in the paper.

We did not use generative AI tools to generate or conduct the research ideas or
experiments, write substantive sections of the paper, generate synthetic
datasets, or prove mathematical claims. All AI-assisted text was reviewed and
edited by the authors, and all technical claims, experimental results, and
citations were independently verified. We take responsibility for the final
content of this work, including any text or other artifacts produced with the
aid of generative AI.

\bibliography{references}

@article{wei2025unsupervised,
  title={Unsupervised Post-Training for Multi-Modal LLM Reasoning via GRPO},
  author={Wei, Lai and Li, Yuting and Wang, Chen and Wang, Yue and Kong, Linghe and Huang, Weiran and Sun, Lichao},
  journal={arXiv preprint arXiv:2505.22453},
  year={2025}
}

@article{grattafiori2024llama,
  author = {Grattafiori, Aaron and Dubey, Abhimanyu and Jauhri, Abhinav and Pandey, Abhinav and Kadian, Abhishek and Al-Dahle, Ahmad and Letman, Aiesha and Mathur, Akhil and Schelten, Alan and Vaughan, Alex and others},
  title = {The llama 3 herd of models},
  journal = {arXiv preprint},
  eprint = {2407.21783},
  archivePrefix = {arXiv},
  year = {2024}
}

@article{guo2025deepseek,
  author = {Guo, Daya and Yang, Dejian and Zhang, Haowei and Song, Junxiao and Zhang, Ruoyu and Xu, Runxin and Zhu, Qihao and Ma, Shirong and Wang, Peiyi and Bi, Xiao and others},
  title = {Deepseek-r1: Incentivizing reasoning capability in llms via reinforcement learning},
  journal = {arXiv preprint},
  eprint = {2501.12948},
  archivePrefix = {arXiv},
  year = {2025}
}

@article{hendrycks2021measuring,
  author = {Hendrycks, Dan and Burns, Collin and Kadavath, Saurav and Arora, Akul and Basart, Steven and Tang, Eric and Song, Dawn and Steinhardt, Jacob},
  title = {Measuring mathematical problem solving with the math dataset},
  journal = {arXiv preprint},
  eprint = {2103.03874},
  archivePrefix = {arXiv},
  year = {2021}
}

@article{yang2025qwen3,
  title={Qwen3 technical report},
  author={Yang, An and Li, Anfeng and Yang, Baosong and Zhang, Beichen and Hui, Binyuan and Zheng, Bo and Yu, Bowen and Gao, Chang and Huang, Chengen and Lv, Chenxu and others},
  journal={arXiv preprint arXiv:2505.09388},
  year={2025}
}

@article{jin2021medqa,
  title={What disease does this patient have? {A} large-scale open domain question answering dataset from medical exams},
  author={Jin, Di and Pan, Eileen and Oufattole, Nassim and Weng, Wei-Hung and Fang, Hanyi and Szolovits, Peter},
  journal={Applied Sciences},
  volume={11},
  number={14},
  pages={6421},
  year={2021},
  publisher={MDPI}
}

@article{hendrycks2020mmlu,
  title={Measuring massive multitask language understanding},
  author={Hendrycks, Dan and Burns, Collin and Basart, Steven and Zou, Andy and Mazeika, Mantas and Song, Dawn and Steinhardt, Jacob},
  journal={arXiv preprint arXiv:2009.03300},
  year={2020}
}

@article{yu2025dapo,
  author = {Yu, Qiying and Zhang, Zheng and Zhu, Ruofei and Yuan, Yufeng and Zuo, Xiaochen and Yue, Yu and Fan, Tiantian and Liu, Gaohong and Liu, Lingjun and Liu, Xin and others},
  title = {Dapo: An open-source llm reinforcement learning system at scale},
  journal = {arXiv preprint},
  eprint = {2503.14476},
  archivePrefix = {arXiv},
  year = {2025}
}

@article{oh2025understanding,
  title={Understanding multimodal llms under distribution shifts: An information-theoretic approach},
  author={Oh, Changdae and Fang, Zhen and Im, Shawn and Du, Xuefeng and Li, Yixuan},
  journal={arXiv preprint arXiv:2502.00577},
  year={2025}
}

@article{hu2025test,
  title={Test-Time Learning for Large Language Models},
  author={Hu, Jinwu and Zhang, Zhitian and Chen, Guohao and Wen, Xutao and Shuai, Chao and Luo, Wei and Xiao, Bin and Li, Yuanqing and Tan, Mingkui},
  journal={arXiv preprint arXiv:2505.20633},
  year={2025}
}

@article{yuan2023revisiting,
  title={Revisiting out-of-distribution robustness in nlp: Benchmarks, analysis, and llms evaluations},
  author={Yuan, Lifan and Chen, Yangyi and Cui, Ganqu and Gao, Hongcheng and Zou, Fangyuan and Cheng, Xingyi and Ji, Heng and Liu, Zhiyuan and Sun, Maosong},
  journal={Advances in Neural Information Processing Systems},
  volume={36},
  pages={58478--58507},
  year={2023}
}

@article{shao2024deepseekmath,
  title={Deepseekmath: Pushing the limits of mathematical reasoning in open language models},
  author={Shao, Zhihong and Wang, Peiyi and Zhu, Qihao and Xu, Runxin and Song, Junxiao and Bi, Xiao and Zhang, Haowei and Zhang, Mingchuan and Li, YK and Wu, Yang and others},
  journal={arXiv preprint arXiv:2402.03300},
  year={2024}
}

@article{zuo2025ttrl,
  title={Ttrl: Test-time reinforcement learning},
  author={Zuo, Yuxin and Zhang, Kaiyan and Sheng, Li and Qu, Shang and Cui, Ganqu and Zhu, Xuekai and Li, Haozhan and Zhang, Yuchen and Long, Xinwei and Hua, Ermo and others},
  journal={arXiv preprint arXiv:2504.16084},
  year={2025}
}

@article{wang2025beyond80,
  title={Beyond the 80/20 rule: High-entropy minority tokens drive effective reinforcement learning for llm reasoning},
  author={Wang, Shenzhi and Yu, Le and Gao, Chang and Zheng, Chujie and Liu, Shixuan and Lu, Rui and Dang, Kai and Chen, Xionghui and Yang, Jianxin and Zhang, Zhenru and others},
  journal={arXiv preprint arXiv:2506.01939},
  year={2025}
}

@article{jayalath2025compute,
  title={Compute as teacher: Turning inference compute into reference-free supervision},
  author={Jayalath, Dulhan and Goel, Shashwat and Foster, Thomas and Jain, Parag and Gururangan, Suchin and Zhang, Cheng and Goyal, Anirudh and Schelten, Alan},
  journal={arXiv preprint arXiv:2509.14234},
  year={2025}
}

@article{zhou2025evolving,
  title={Evolving language models without labels: Majority drives selection, novelty promotes variation},
  author={Zhou, Yujun and Liang, Zhenwen and Liu, Haolin and Yu, Wenhao and Panaganti, Kishan and Song, Linfeng and Yu, Dian and Zhang, Xiangliang and Mi, Haitao and Yu, Dong},
  journal={arXiv preprint arXiv:2509.15194},
  year={2025}
}

@article{liu2025ettrl,
  title={Ettrl: Balancing exploration and exploitation in llm test-time reinforcement learning via entropy mechanism},
  author={Liu, Jia and He, ChangYi and Lin, YingQiao and Yang, MingMin and Shen, FeiYang and Liu, ShaoGuo},
  journal={arXiv preprint arXiv:2508.11356},
  year={2025}
}

@article{wu2025spine,
  title={Spine: Token-selective test-time reinforcement learning with entropy-band regularization},
  author={Wu, Jianghao and George, Yasmeen and Ye, Jin and Wu, Yicheng and Schmidt, Daniel F and Cai, Jianfei},
  journal={arXiv preprint arXiv:2511.17938},
  year={2025}
}

@article{sheng2024hybridflow-verl,
  title   = {HybridFlow: A Flexible and Efficient RLHF Framework},
  author  = {Guangming Sheng and Chi Zhang and Zilingfeng Ye and Xibin Wu and Wang Zhang and Ru Zhang and Yanghua Peng and Haibin Lin and Chuan Wu},
  year    = {2024},
  journal = {arXiv preprint arXiv: 2409.19256}
}

@article{du2026distribution-DARE-xiaomeng,
  title={Distribution-Aware Reward Estimation for Test-Time Reinforcement Learning},
  author={Du, Bodong and Huang, Xuanqi and Li, Xiaomeng},
  journal={arXiv preprint arXiv:2601.21804},
  year={2026}
}

@article{agarwal2025unreasonable,
  title={The unreasonable effectiveness of entropy minimization in llm reasoning},
  author={Agarwal, Shivam and Zhang, Zimin and Yuan, Lifan and Han, Jiawei and Peng, Hao},
  journal={arXiv preprint arXiv:2505.15134},
  year={2025}
}

@article{hosseini2025cg,
  title={CG-TTRL: Context-Guided Test-Time Reinforcement Learning for On-Device Large Language Models},
  author={Hosseini, Peyman and Bohdal, Ondrej and Ceritli, Taha and Castro, Ignacio and Purver, Matthew and Ozay, Mete and Michieli, Umberto},
  journal={arXiv preprint arXiv:2511.06430},
  year={2025}
}

@article{zhao2025learning,
  title={Learning to reason without external rewards},
  author={Zhao, Xuandong and Kang, Zhewei and Feng, Aosong and Levine, Sergey and Song, Dawn},
  journal={arXiv preprint arXiv:2505.19590},
  year={2025}
}

@article{singh2025ttrv,
  title={TTRV: Test-Time Reinforcement Learning for Vision Language Models},
  author={Singh, Akshit and Marjit, Shyam and Lin, Wei and Gavrikov, Paul and Yeung-Levy, Serena and Kuehne, Hilde and Feris, Rogerio and Doveh, Sivan and Glass, James and Mirza, M Jehanzeb},
  journal={arXiv preprint arXiv:2510.06783},
  year={2025}
}

@article{shi2026experiential-erl,
  title={Experiential reinforcement learning},
  author={Shi, Taiwei and Chen, Sihao and Jiang, Bowen and Song, Linxin and Yang, Longqi and Zhao, Jieyu},
  journal={arXiv preprint arXiv:2602.13949},
  year={2026}
}

@article{yang2026self-jindong,
  title={Self-Distilled RLVR},
  author={Yang, Chenxu and Qin, Chuanyu and Si, Qingyi and Chen, Minghui and Gu, Naibin and Yao, Dingyu and Lin, Zheng and Wang, Weiping and Wang, Jiaqi and Duan, Nan},
  journal={arXiv preprint arXiv:2604.03128},
  year={2026}
}

@inproceedings{agarwal2024policy-4,
  title={On-policy distillation of language models: Learning from self-generated mistakes},
  author={Agarwal, Rishabh and Vieillard, Nino and Zhou, Yongchao and Stanczyk, Piotr and Garea, Sabela Ramos and Geist, Matthieu and Bachem, Olivier},
  booktitle={The twelfth international conference on learning representations},
  year={2024}
}

@article{xiao2026mimo-6,
  title={Mimo-v2-flash technical report},
  author={Xiao, Bangjun and Xia, Bingquan and Yang, Bo and Gao, Bofei and Shen, Bowen and Zhang, Chen and He, Chenhong and Lou, Chiheng and Luo, Fuli and Wang, Gang and others},
  journal={arXiv preprint arXiv:2601.02780},
  year={2026}
}

@article{zhao2026self-7,
  title={Self-Distilled Reasoner: On-Policy Self-Distillation for Large Language Models},
  author={Zhao, Siyan and Xie, Zhihui and Liu, Mengchen and Huang, Jing and Pang, Guan and Chen, Feiyu and Grover, Aditya},
  journal={arXiv preprint arXiv:2601.18734},
  year={2026}
}

@article{hubotter2026reinforcement-8,
  title={Reinforcement Learning via Self-Distillation},
  author={H{\"u}botter, Jonas and L{\"u}beck, Frederike and Behric, Lejs and Baumann, Anton and Bagatella, Marco and Marta, Daniel and Hakimi, Ido and Shenfeld, Idan and Buening, Thomas Kleine and Guestrin, Carlos and others},
  journal={arXiv preprint arXiv:2601.20802},
  year={2026}
}

@article{shenfeld2026self-38,
  title={Self-Distillation Enables Continual Learning},
  author={Shenfeld, Idan and Damani, Mehul and H{\"u}botter, Jonas and Agrawal, Pulkit},
  journal={arXiv preprint arXiv:2601.19897},
  year={2026}
}

@article{ye2026policy-39,
  title={On-policy context distillation for language models},
  author={Ye, Tianzhu and Dong, Li and Wu, Xun and Huang, Shaohan and Wei, Furu},
  journal={arXiv preprint arXiv:2602.12275},
  year={2026}
}

@article{sang2026policy-40,
  title={On-Policy Self-Distillation for Reasoning Compression},
  author={Sang, Hejian and Xu, Yuanda and Zhou, Zhengze and He, Ran and Wang, Zhipeng and Sun, Jiachen},
  journal={arXiv preprint arXiv:2603.05433},
  year={2026}
}

@article{penaloza2026privileged-41,
  title={Privileged Information Distillation for Language Models},
  author={Penaloza, Emiliano and Vattikonda, Dheeraj and Gontier, Nicolas and Lacoste, Alexandre and Charlin, Laurent and Caccia, Massimo},
  journal={arXiv preprint arXiv:2602.04942},
  year={2026}
}

@article{fu2026revisiting-37,
  title={Revisiting On-Policy Distillation: Empirical Failure Modes and Simple Fixes},
  author={Fu, Yuqian and Huang, Haohuan and Jiang, Kaiwen and Zhu, Yuanheng and Zhao, Dongbin},
  journal={arXiv preprint arXiv:2603.25562},
  year={2026}
}

@article{zelikman2022star-221,
  title={Star: Bootstrapping reasoning with reasoning},
  author={Zelikman, Eric and Wu, Yuhuai and Mu, Jesse and Goodman, Noah},
  journal={Advances in Neural Information Processing Systems},
  volume={35},
  pages={15476--15488},
  year={2022}
}

@article{madaan2023self-222,
  title={Self-refine: Iterative refinement with self-feedback},
  author={Madaan, Aman and Tandon, Niket and Gupta, Prakhar and Hallinan, Skyler and Gao, Luyu and Wiegreffe, Sarah and Alon, Uri and Dziri, Nouha and Prabhumoye, Shrimai and Yang, Yiming and others},
  journal={Advances in neural information processing systems},
  volume={36},
  pages={46534--46594},
  year={2023}
}

@article{shinn2023reflexion-223,
  title={Reflexion: Language agents with verbal reinforcement learning},
  author={Shinn, Noah and Cassano, Federico and Gopinath, Ashwin and Narasimhan, Karthik and Yao, Shunyu},
  journal={Advances in neural information processing systems},
  volume={36},
  pages={8634--8652},
  year={2023}
}

@article{zhang2025agent-224,
  title={Agent learning via early experience},
  author={Zhang, Kai and Chen, Xiangchao and Liu, Bo and Xue, Tianci and Liao, Zeyi and Liu, Zhihan and Wang, Xiyao and Ning, Yuting and Chen, Zhaorun and Fu, Xiaohan and others},
  journal={arXiv preprint arXiv:2510.08558},
  year={2025}
}

@article{song2026expanding,
  title={Expanding the Capabilities of Reinforcement Learning via Text Feedback},
  author={Song, Yuda and Chen, Lili and Tajwar, Fahim and Munos, Remi and Pathak, Deepak and Bagnell, J Andrew and Singh, Aarti and Zanette, Andrea},
  journal={arXiv preprint arXiv:2602.02482},
  year={2026}
}

@article{zhang2026reinforcement,
  title={Reinforcement-aware knowledge distillation for LLM reasoning},
  author={Zhang, Zhaoyang and Jiang, Shuli and Shen, Yantao and Zhang, Yuting and Ram, Dhananjay and Yang, Shuo and Tu, Zhuowen and Xia, Wei and Soatto, Stefano},
  journal={arXiv preprint arXiv:2602.22495},
  year={2026}
}

@article{chen2024more,
  title={Are more llm calls all you need? towards the scaling properties of compound ai systems},
  author={Chen, Lingjiao and Davis, Jared and Hanin, Boris and Bailis, Peter and Stoica, Ion and Zaharia, Matei and Zou, James},
  journal={Advances in Neural Information Processing Systems},
  volume={37},
  pages={45767--45790},
  year={2024}
}

@article{majumdar2026generative,
  title={Generative AI voting: fair collective choice is resilient to LLM biases and inconsistencies},
  author={Majumdar, Srijoni and Elkind, Edith and Pournaras, Evangelos},
  journal={EPJ Data Science},
  year={2026},
  publisher={Springer}
}

@article{he2026ttsr,
  title={TTSR: Test-Time Self-Reflection for Continual Reasoning Improvement},
  author={He, Haoyang and Rong, Zihua and Zhao, Liangjie and Zhao, Yunjia and Yang, Lan and Zhang, Honggang},
  journal={arXiv preprint arXiv:2603.03297},
  year={2026}
}

@article{yan2026if-mv,
  title={What If Consensus Lies? Selective-Complementary Reinforcement Learning at Test Time},
  author={Yan, Dong and Liang, Jian and Wang, Yanbo and Lu, Shuo and He, Ran and Tan, Tieniu},
  journal={arXiv preprint arXiv:2603.19880},
  year={2026}
}

@article{wang2026test,
  title={Test-time RL alignment exposes task familiarity artifacts in LLM benchmarks},
  author={Wang, Kun and Heckel, Reinhard},
  journal={arXiv preprint arXiv:2603.12875},
  year={2026}
}

@article{yang2026ttcs,
  title={TTCS: Test-Time Curriculum Synthesis for Self-Evolving},
  author={Yang, Chengyi and Xiang, Zhishang and Tang, Yunbo and Teng, Zongpei and Huang, Chengsong and Long, Fei and Liu, Yuhan and Su, Jinsong},
  journal={arXiv preprint arXiv:2601.22628},
  year={2026}
}

@article{khattar2026amplification,
  title={Amplification Effects in Test-Time Reinforcement Learning: Safety and Reasoning Vulnerabilities},
  author={Khattar, Vanshaj and Choudhury, Moumita and Liu, Jing and Koike-Akino, Toshiaki and Jin, Ming and Wang, Ye and others},
  journal={arXiv preprint arXiv:2603.15417},
  year={2026}
}

@inproceedings{tang2025medagentsbench,
  title={MedAgentsBench: Benchmarking Thinking Models and Agent Frameworks for Complex Medical Reasoning},
  author = {Tang, Xiangru and Shao, Daniel and Sohn, Jiwoong and Chen, Jiapeng and Zhang, Jiayi and Xiang, Jinyu and Wu, Fang and Zhao, Yilun and Wu, Chenglin and Shi, Wenqi and Cohan, Arman and Gerstein, Mark},
  journal = {arXiv preprint arXiv:2503.07459},
  year = {2025},
}
\bibliographystyle{plainnat}

%%%%%%%%%%%%%%%%%%%%%%%%%%%%%%%%%%%%%%%%%%%%%%%%%%%%%%%%%%%%

\newpage
\appendix

\section{Algorithm}\label{app_Algorithm}
Algorithm~\ref{alg:rcts} summarizes one RCTS test-time update for an unlabeled
query. RCTS first freezes the current policy as a rollout snapshot and uses it
to generate query-only student trajectories, diagnostic reflections, and
reflection-conditioned teacher trajectories. The teacher trajectories are then
aggregated into a weighted answer distribution to provide trajectory-level
pseudo-supervision, while CGTD identifies student tokens whose empirical usage
deviates most from the reflection-conditioned teacher group. Finally, the
current policy is updated by a mask-selective GRPO objective on the selected
query-only student tokens, with a masked KL regularizer to the frozen base
policy. Teacher tokens are never used as direct supervised targets.

\begin{algorithm}[h]
\caption{RCTS test-time update for one unlabeled query}
\label{alg:rcts}
\DontPrintSemicolon
\SetAlgoLined
\KwIn{
Unlabeled query $q$; current policy $\policy_\theta$; base policy
$\policy_{\base}$; rollout size $N$; token-selection ratio $k$;
KL weight $\beta_{\KL}$; clip range
$(\varepsilon_{\mathrm{low}},\varepsilon_{\mathrm{up}})$.
}
\KwOut{Updated policy parameters $\theta$.}

\BlankLine
$\theta_{\mathrm{old}} \leftarrow \theta$ and freeze
$\policy_{\theta_{\mathrm{old}}}$ for rollout-dependent signal construction\;

\BlankLine
\textbf{Student rollouts.}
For $i=1,\ldots,N$, sample
$y_i^\stu\sim\policy_{\theta_{\mathrm{old}}}(\cdot\mid q)$;
set $\mathcal{Y}_q^\stu=\{y_i^\stu\}_{i=1}^{N}$ and
$\alpha_i^\stu=\Ans(y_i^\stu)$\;

\BlankLine
\textbf{Reflection-conditioned teacher rollouts.}
Generate diagnostic reflections
$\mathcal{R}_q=\{r_m\}_{m=1}^{N}
=\operatorname{Reflect}_{\theta_{\mathrm{old}}}^{(N)}
(q,\mathcal{Y}_q^\stu)$\;
For $m=1,\ldots,N$, sample
$y_m^\tea\sim
\policy_{\theta_{\mathrm{old}}}(\cdot\mid q,r_m)$;
set $\mathcal{Y}_q^\tea=\{y_m^\tea\}_{m=1}^{N}$ and
$\alpha_m^\tea=\Ans(y_m^\tea)$\;

\BlankLine
\textbf{Teacher-weighted answer support.}
Compute length-normalized teacher scores $s_m$ by Eq.~\ref{eq:teacher_score}
and normalized weights $\lambda_m$ by Eq.~\ref{eq:teacher_weight}\;
Construct the teacher-weighted answer distribution
$P_q^\tea(\alpha)$ by Eq.~\ref{eq:teacher_answer_dist}\;
For each student trajectory, assign teacher-supported consistency
$c_i=P_q^\tea(\alpha_i^\stu)$\;
Compute query-level teacher confidence $\omega_q^\tea$ by
Eq.~\ref{eq:teacher_confidence}\;

\BlankLine
\textbf{CGTD token masking.}
Estimate position-wise empirical token distributions
$p_t^\stu$ and $p_t^\tea$ from student and teacher groups by
Eq.~\ref{eq:token_dist}\;
Compute the position-level gap $\delta_t$ by Eq.~\ref{eq:tv_gap}\;
\For{$i=1,\ldots,N$}{
    Compute CGTD scores $S_{i,t}^\stu$ for realized student tokens by
    Eq.~\ref{eq:student_cgtd}\;
    Let $\mathcal{P}_i=\{t:S_{i,t}^\stu>0\}$ and
    $K_i=\lceil k|\mathcal{P}_i|\rceil$\;
    Set $\mathcal{M}_i^\stu$ to the $K_i$ positions in $\mathcal{P}_i$
    with the largest CGTD scores; if $\mathcal{P}_i=\emptyset$, set
    $\mathcal{M}_i^\stu=\emptyset$\;
}

\BlankLine
\textbf{Mask-selective GRPO update.}
Teacher trajectories are used only to construct answer-level support and CGTD
masks; no teacher token is optimized as a supervised target\;
Compute student advantages
$A_i^\stu$ from $\{c_i\}_{i=1}^{N}$ and $\omega_q^\tea$
by Eq.~\ref{eq:grpo_advantage}\;
Update $\policy_\theta$ by minimizing
\[
    \Loss(\theta)
    =
    \Loss_{\PG}(\theta)
    +
    \beta_{\KL}\Loss_{\KL}(\theta),
\]
where $\Loss_{\PG}$ is applied only to selected query-only student tokens
$\{(i,t):t\in\mathcal{M}_i^\stu\}$ and $\Loss_{\KL}$ regularizes the same
masked positions toward $\policy_{\base}$\;

\KwRet{updated $\theta$}\;
\end{algorithm}

\section{Batched Reflection Prompts}
\label{app_reflection_prompt}

The reflection prompt is designed to provide diagnostic feedback without
revealing, confirming, or hinting at the final answer. For each query, the
prompt receives the original question and the sampled student attempts, and
returns one reflection per attempt. These reflections are used only as
prompt-side feedback for reflection-conditioned teacher rollouts and are not
directly optimized by the RCTS objective. The concrete prompt templates for
MedQA and mathematical reasoning are shown in
Tables~\ref{tab:prompt_reflection-med} and~\ref{tab:prompt_reflection-math},
respectively.

\begin{table}[h]
\centering
\caption{Batched Reflection Prompting for MedQA.}
\label{tab:prompt_reflection-med}
\begin{tcolorbox}[
  enhanced,
  sharp corners,
  colback=gray!8,           % 背景灰色（统一风格）
  colframe=black!20,        % 边框淡黑色
  boxrule=0.5pt,
  width=\textwidth,     % 适配双栏布局
  title={\textbf{Batched Reflection Prompting for MedQA}}
]
\footnotesize
\textbf{Batched Reflection User Prompt Template} \\
\textit{“
You are a rigorous medical reasoning reviewer. You will be shown a multiple-choice clinical question and N attempted solutions. For each attempt produce ONE focused reflection that critiques THAT SPECIFIC attempt in concrete, problem-grounded terms.\\
Examine: formatting (missing \texttt{\textbackslash boxed\{X\}} A-J letter, use of <answer>), length/structure, concrete clinical / biomedical reasoning errors, internal inconsistencies, and what to verify on retry.\\
Each reflection must (a) be SPECIFIC to THIS attempt; (b) NOT reveal, name, confirm, or rank any specific answer option letter; (c) be 2–5 sentences; (d) be DISTINCT across attempts.\\
Output format: exactly N reflection blocks, in order:
  <reflection i="1">...</reflection>
  ... up to <reflection i="N">...</reflection>
Return ONLY the reflection blocks, nothing else.
”} \\[2pt]

\textbf{User prompt.} \\
\textit{“
Question \\
\{question\}\\
8 Student Attempts\\
Attempt 1\\
{attempt 1 tail excerpt}\\
Attempt 2\\
{attempt 2 tail excerpt}\\
...\\
Attempt 8\\
{attempt 8 tail excerpt}\\
Now produce exactly 8 <reflection i="k"> blocks, one per attempt, in order (k from 1 to 8). Focus on format, length, concrete reasoning errors visible in that attempt, internal inconsistencies, and what to re-verify on a retry. Do NOT reveal, confirm, or hint at the correct final answer. Make each reflection distinct.
”} \\[2pt]

\end{tcolorbox}
\end{table}

\begin{table}[h]
\centering
\caption{Batched Reflection Prompting for Math.}
\label{tab:prompt_reflection-math}
\begin{tcolorbox}[
  enhanced,
  sharp corners,
  colback=gray!8,           % 背景灰色（统一风格）
  colframe=black!20,        % 边框淡黑色
  boxrule=0.5pt,
  width=\textwidth,     % 适配双栏布局
  title={\textbf{Batched Reflection Prompting for Math}}
]
\footnotesize
\textbf{Batched Reflection User Prompt Template} \\
\textit{“
You are a rigorous mathematical reasoning reviewer. You will be shown a math problem and N attempted solutions. For each attempt, produce ONE focused reflection that critiques THAT SPECIFIC attempt in concrete, problem-grounded terms.\\
For each reflection examine and point out where relevant: formatting (missing/extra \texttt{\textbackslash boxed\{\}}), length and structure issues, concrete reasoning errors visible in the attempt, internal inconsistencies, and what to verify on a retry.\\
Each reflection must (a) be SPECIFIC — reference the step, quantity, or transition in THIS attempt; (b) NOT reveal, confirm, or hint at any specific final numeric answer; (c) be 2–5 sentences, concrete and actionable; (d) be DISTINCT across attempts.\\
Output format: exactly N reflection blocks, in order, using
  <reflection i="1">...</reflection>
  <reflection i="2">...</reflection>
  ... up to <reflection i="N">...</reflection>
Return ONLY the reflection blocks, nothing else.
”} \\[2pt]

\textbf{User prompt.} \\
\textit{“
Question \\
\{problem\}\\
\{N\} Student Attempts\\
Attempt 1\\
{attempt 1 excerpt}\\
Attempt 2\\
{attempt 2 excerpt}\\
...\\
Attempt N\\
{attempt N excerpt}\\
Now produce exactly {N} <reflection i="k"> blocks, one per attempt, in order (k from 1 to {N}). Focus on format, length, concrete reasoning errors visible in that attempt, internal inconsistencies, and what to re-verify on a retry. Do NOT reveal, confirm, or hint at the correct final answer. Make each reflection distinct.
”} \\[2pt]

\end{tcolorbox}

\end{table}

\section{Experimental Configuration and Reproducibility}
\label{app:reproducibility}

To facilitate reproducibility, Table~\ref{tab:training_config} summarizes the
core optimization and rollout configuration used in our RL experiments. Unless
otherwise specified, all methods and ablations are run under the same base
optimization setup, sampling budget, and sequence length limits.
Method-specific components, such as reward construction, token-level masking,
and reflection-conditioned teacher rollouts, are varied independently as
described in the corresponding experimental sections.

\begin{table}[htbp]
\centering
\small
\caption{Core experimental configuration used in our RL experiments.}
\label{tab:training_config}
\begin{tabular}{ll}
\toprule
\textbf{Configuration} & \textbf{Value} \\
\midrule
\multicolumn{2}{l}{\textit{Common optimization and rollout settings}} \\
\midrule
Base models & Qwen3-4B-Instruct-2507 / Llama-3.2-3B-Instruct \\
Optimizer & AdamW \\
Learning rate & $1\times 10^{-6}$ \\
Total RL steps & 200 \\
Train batch size & 8 \\
Policy mini-batch size & 8 \\
Rollout size per group & $N=8$ \\
KL coefficient & $\beta_{\mathrm{KL}}=0.001$ \\
Maximum prompt length & 12,288 tokens \\
Maximum response length & 4,096 tokens \\
Rollout temperature & 0.7 \\
Rollout top-$p$ & 0.8 \\
Rollout top-$k$ & 20 \\
Precision & bfloat16 \\
Hardware & 8 $\times$ NVIDIA H200 141GB GPUs \\
\midrule
\multicolumn{2}{l}{\textit{RCTS-specific settings}} \\
\midrule
Student rollout size & $N=8$ \\
Teacher rollout size & $N=8$ \\
CGTD token-selection ratio & $k=0.2$ \\
Reflection context length & Last 1024 tokens per student attempt \\
\bottomrule
\end{tabular}
\end{table}

\section{Evaluation Protocol: Answer Extraction}
\label{app:answer_extraction}

For math problems, we extract the final answer from the model's long-form
solution by searching for the final boxed expression. If the response contains
special box delimiters, we use the last span between
\texttt{<|begin\_of\_box|>} and \texttt{<|end\_of\_box|>}; otherwise, we
extract the content of the last LaTeX \texttt{\textbackslash boxed\{\}}
expression. Responses without a valid boxed answer are treated as missing
predictions.

For multiple-choice questions, we use a stricter option extractor for
voting-based evaluation: the prediction must appear as
\texttt{\textbackslash boxed\{X\}}, where $X$ is an uppercase option letter
from A to J. The extracted option letter is normalized to uppercase. If no
valid boxed option is found, the response is treated as missing.

Missing predictions are counted as incorrect for P@1 and majority voting, and
they do not contribute a valid answer candidate in answer-frequency based
pseudo-reward construction.

\begin{table}[h]
\centering
\small
\caption{Answer extraction rules for long-form model responses.}
\label{tab:answer_extraction}
\begin{tabular}{p{0.22\linewidth}p{0.68\linewidth}}
\toprule
\textbf{Task type} & \textbf{Extraction rule} \\
\midrule
Math reasoning &
We extract the final answer from the last boxed expression in the response.
If the response contains \texttt{<|begin\_of\_box|>} and
\texttt{<|end\_of\_box|>} delimiters, we take the last delimited span.
Otherwise, we take the content of the last LaTeX
\texttt{\textbackslash boxed\{\}} expression. Responses without a valid boxed
expression are marked as missing. \\
\midrule
Multiple-choice reasoning &
We extract a single option letter from a strict boxed format,
\texttt{\textbackslash boxed\{X\}}, where $X\in\{A,\ldots,J\}$. The option
letter is normalized to uppercase. Responses without a valid boxed option are
marked as missing for voting-based evaluation. \\
\bottomrule
\end{tabular}
\end{table}

\section{Qualitative Example: Reflection Corrects an Objective Misinterpretation}
\label{app:qualitative_reflection}

Table~\ref{app:reflection_case} provides a representative example illustrating
how reflection helps recover from an initially wrong reasoning path. In the
first answer, the model correctly recognizes the geometric structure of the
rhombus and derives the orthogonality condition between the two diagonal
directions. However, it misinterprets the problem objective: instead of finding
the greatest lower bound of $BD^2$, it treats the task as maximizing $BD^2$
and even produces the erroneous boxed target
$\boxed{\sup\{BD^2\}-\varepsilon}$.

The reflection does not simply provide the final answer. Instead, it diagnoses
the failure mode of the initial reasoning: the parametrization and expression
for $BD^2$ are useful, but the model has not analyzed the required minimum or
infimum. This feedback redirects the subsequent reasoning toward the correct
objective while preserving the valid intermediate derivations. With this
reflection, the model reuses the hyperbolic parametrization, derives the
feasibility condition $|\tanh\beta|>5/6$, and analyzes the boundary case
$|\tanh\beta|\to 5/6^{+}$. This leads to $BD^2>480$ for all feasible rhombi,
with values arbitrarily close to $480$, yielding the correct final answer
$\boxed{480}$.

This example shows that reflection can act as a targeted diagnostic signal:
rather than replacing the solver's reasoning, it identifies which part of the
initial chain should be corrected and guides the model to complete the missing
infimum analysis.

\begin{table*}[h]
\centering
\caption{
A representative case where reflection corrects an initially wrong answer.
We show verbatim excerpts from model outputs; ellipses indicate omitted
intermediate reasoning for readability.
}
\label{app:reflection_case}
\begin{tcolorbox}[
  enhanced,
  sharp corners,
  colback=gray!6,
  colframe=black!20,
  boxrule=0.5pt,
  width=\textwidth,
  title={\textbf{Example of reflection correcting an initially wrong reasoning path.}}
]
\scriptsize
\setlength{\parskip}{2pt}

\noindent\textbf{Problem.}
\emph{
Let $A$, $B$, $C$, and $D$ be points on
$\frac{x^2}{20}-\frac{y^2}{24}=1$ such that $ABCD$ is a rhombus whose
diagonals intersect at the origin. Find the greatest real number that is less
than $BD^2$ for all such rhombi.
}

\medskip
\noindent\textbf{First answer (excerpt, incorrect).}
\begin{quote}
We are to find the greatest real number that is less than $BD^2$ for all such
rhombi. That is, we want:
\[
\sup \left\{ r \mid r < BD^2 \text{ for all such rhombi } ABCD \right\}.
\]
So, we are looking for the least upper bound (supremum) of $BD^2$, and then
take the greatest real number strictly less than that \ldots

But since it says ``the greatest real number that is less than $BD^2$ for all
such rhombi'', we are to find:
\[
\boxed{\sup\{BD^2\}-\varepsilon}
\quad \text{for any } \varepsilon>0.
\]
So ultimately, we want the supremum of $BD^2$ over all such rhombi \ldots

\[
\tanh\theta \tanh\phi = -\frac{5}{6}.
\]
\ldots We now want to maximize $BD^2 = 176c - 96$ \ldots
\end{quote}

\medskip
\noindent\textbf{Reflection.}
\begin{quote}
The attempt correctly parametrizes points on the hyperbola using hyperbolic
functions and derives the condition
$\tanh u \tanh v = -\frac{5}{6}$ from orthogonality. However, it then computes
$BD^2 = 176\cosh^2 v - 96$ without addressing the constraint or exploring the
range of $v$ under the hyperbolic condition. The expression for $BD^2$ is
valid, but the attempt stops short of analyzing its minimum or infimum,
missing the core objective of finding the greatest lower bound for $BD^2$
across all such rhombi.
\end{quote}

\medskip
\noindent\textbf{Answer with reflection (excerpt, correct).}
\begin{quote}
We are to find the greatest real number that is less than $BD^2$ for all such
rhombi --- that is, find the greatest lower bound (infimum) of $BD^2$ over all
such rhombi.

\ldots We must have
\[
\tanh\alpha \tanh\beta = -\frac{5}{6}.
\]
Now, we want to compute $BD^2=4(c^2+d^2)$, where $Q=(c,d)$, so:
\[
c^2+d^2=20\cosh^2\beta+24\sinh^2\beta.
\]
We want to minimize this expression \ldots Since
$\tanh\alpha=-\frac{5}{6}\cdot\frac{1}{\tanh\beta}$ and
$|\tanh\alpha|<1$, we must have
\[
|\tanh\beta|>\frac{5}{6}.
\]
\ldots
\[
f(\beta)=20\cosh^2\beta+24\sinh^2\beta
        =22\cosh 2\beta-2.
\]
Taking $|\tanh\beta|\to\frac{5}{6}^{+}$ gives
\[
\cosh 2\beta
=
\frac{1+(5/6)^2}{1-(5/6)^2}
=
\frac{61}{11},
\]
and hence
\[
f(\beta)=22\cdot\frac{61}{11}-2=120.
\]
Therefore,
\[
BD^2=4(c^2+d^2)>480.
\]
So $BD^2>480$ for all such rhombi, and 480 is a lower bound but not attained.
Thus, the greatest real number less than $BD^2$ for all such rhombi is:
\[
\boxed{480}.
\]
\end{quote}

\end{tcolorbox}

\end{table*}

% =========================================================
% Additional Appendix Material Added from Rebuttal Results
% =========================================================

\section{Complete Ablation Results}
\label{app:full_ablation}

For completeness, Table~\ref{tab:full_ablation_appendix} reports the full
ablation study across all four benchmarks. This extends the main-text ablation,
which focuses on MMLU-Hard and AIME24, by additionally reporting MedQA and
AMC23. The same notation is used as in the main paper.

\begin{table*}[h]
\centering
\resizebox{.98\linewidth}{!}{
\begin{tabular}{l|ccc|ccc|ccc|ccc}
\toprule
\multirow{2}{*}{\textbf{Name}} 
& \multicolumn{3}{c|}{\textbf{MedQA}} 
& \multicolumn{3}{c|}{\textbf{MMLU-Hard}} 
& \multicolumn{3}{c|}{\textbf{AMC23}} 
& \multicolumn{3}{c}{\textbf{AIME24}} \\
\cmidrule(lr){2-4}
\cmidrule(lr){5-7}
\cmidrule(lr){8-10}
\cmidrule(lr){11-13}
& \textbf{P@1} & \textbf{P@8} & \textbf{Maj@8} 
& \textbf{P@1} & \textbf{P@8} & \textbf{Maj@8}
& \textbf{P@1} & \textbf{P@8} & \textbf{Maj@8}
& \textbf{P@1} & \textbf{P@8} & \textbf{Maj@8} \\
\midrule

Zero-shot 
& $72.40$ & $86.40$ & $74.00$ 
& $24.66$ & $45.21$ & $21.92$
& $65.00$ & $80.00$ & $80.00$ 
& $23.33$ & $33.33$ & $30.00$ \\

w/ Reflection
& $76.40$ & $86.40$ & $76.00$ 
& $26.02$ & $52.05$ & $28.76$
& $82.50$ & $87.50$ & $82.50$ 
& $20.00$ & $36.67$ & $33.33$ \\

w/ TWS
& $76.80$ & $87.20$ & $76.60$
& $28.76$ & $53.42$ & $26.02$
& $82.50$ & $95.00$ & $92.50$
& $36.67$ & $50.00$ & $46.67$ \\

w/ TWS$^\dagger$
& $76.60$ & $87.50$ & $78.60$
& $30.14$ & $53.42$ & $31.50$
& $82.50$ & $95.00$ & $95.00$
& $36.67$ & $56.67$ & $56.67$ \\

w/ TWS + TopK
& $76.20$ & $87.60$ & $76.60$
& $30.14$ & $52.05$ & $26.02$
& $82.50$ & $95.00$ & $92.50$
& $36.67$ & $50.00$ & $46.67$ \\

w/ TWS + TopK$^\dagger$
& $76.60$ & $88.20$ & $79.00$
& $32.88$ & $53.42$ & $31.50$
& $85.00$ & $95.00$ & $92.50$
& $40.00$ & $56.67$ & $53.33$ \\

w/ TWS + CGTD
& $77.20$ & $87.80$ & $77.20$
& $32.88$ & $53.42$ & $30.14$
& $82.50$ & $95.00$ & $92.50$
& $40.00$ & $53.33$ & $46.67$ \\

w/ TWS + CGTD$^\dagger$
& $77.60$ & $88.20$ & $79.00$
& $35.62$ & $54.79$ & $34.25$
& $85.00$ & $95.00$ & $95.00$
& $40.00$ & $60.00$ & $56.67$ \\

\bottomrule
\end{tabular}}
\caption{
Ablation study of \method{} on four benchmarks using Qwen3-4B-Instruct.
TWS denotes teacher-weighted supervision, and CGTD denotes Cross-Group Token
Divergence. w/ Reflection denotes inference with reflection-conditioned prompts but without
any update. $^\dagger$ indicates reflection-conditioned teacher-side inference;
otherwise, query-only student-side inference is used. TWS + TopK denotes an
entropy-based token-selection baseline.
}
\label{tab:full_ablation_appendix}
\end{table*}

\section{CGTD Diagnostic on a Fixed Student Trajectory}
\label{app:cgtd_diagnostic}

To better understand what CGTD selects beyond local token uncertainty, we
perform a controlled diagnostic on a fixed AMC23 student response. Random
selection, entropy TopK, and CGTD are all applied to the same 3,030-token
student trajectory. CGTD uses the same reflection-conditioned teacher group
used by RCTS, while the entropy baseline ranks tokens according to local
predictive entropy.

\begin{table}[h]
\centering
\small
\caption{Token-selection diagnostic on the same fixed 3,030-token AMC23
student response. ``Early / middle / late'' reports the number of selected
tokens in three equal-length response regions.}
\label{tab:cgtd_diagnostic}
\begin{tabular}{lcccc}
\toprule
\textbf{Selector} & \textbf{Selected} &
\textbf{Early / middle / late} &
\textbf{Mean entropy} &
\textbf{Jaccard w/ CGTD} \\
\midrule
Random-20\% & 606 (20.0\%) & 185 / 203 / 218 & 0.172 & 11.4\% \\
Entropy TopK & 606 (20.0\%) & 148 / 171 / 287 & 0.832 & 7.9\% \\
\textbf{CGTD} & 555 (18.3\%) & 189 / 211 / 155 & \textbf{0.124} & -- \\
\bottomrule
\end{tabular}
\end{table}

Entropy TopK strongly concentrates on high-uncertainty positions and selects
relatively more tokens near the end of the response, where verification and
transition spans are common. By contrast, CGTD selects substantially
lower-entropy tokens and places relatively more mass in the early and middle
regions of the same trajectory. The Jaccard overlap between Entropy TopK and
CGTD is only 7.9\%, showing that CGTD does not simply recover a local
uncertainty criterion.

Inspection of the selected spans further indicates that entropy-based
selection often emphasizes generic transition and verification tokens,
whereas CGTD more frequently highlights problem-specific algebraic relations
and transformations whose usage changes between query-only and
reflection-conditioned contexts. We therefore interpret CGTD as a detector of
student-specific cross-context deviations rather than as a causal
localization mechanism for answer-determining tokens.

This distinction is also reflected in the ablation results. Replacing
entropy TopK with CGTD improves MMLU-Hard P@1/Maj@8 from 30.14/26.02 to
32.88/30.14, and improves AIME24 P@1/P@8 from 36.67/50.00 to
40.00/53.33.

\section{Additional Robustness and Sampling-Budget Controls}
\label{app:robustness_compute}

\subsection{Multi-Seed Evaluation}

We repeat TTRL, DARE, and RCTS over three independent adaptation runs on
MMLU-Hard and AIME24. Table~\ref{tab:multiseed_appendix} reports mean
$\pm$ standard deviation. RCTS obtains the highest mean across all reported
metrics, while exhibiting equal or lower variation in most comparisons. We
interpret these results as evidence of run-to-run robustness rather than as a
claim of statistical significance, especially on the 30-problem AIME24 set.

\begin{table*}[h]
\centering
\small
\caption{Three-run comparison on MMLU-Hard and AIME24 using
Qwen3-4B-Instruct-2507.}
\label{tab:multiseed_appendix}
\begin{tabular}{llccc}
\toprule
\textbf{Dataset} & \textbf{Method} & \textbf{P@1} & \textbf{P@8} & \textbf{Maj@8} \\
\midrule
MMLU-Hard
& TTRL & $28.76\pm1.37$ & $51.59\pm2.09$ & $26.48\pm0.80$ \\
& DARE & $31.04\pm2.09$ & $49.77\pm2.09$ & $26.94\pm2.09$ \\
& \textbf{RCTS} & $\mathbf{32.88\pm1.37}$ & $\mathbf{53.42\pm1.37}$ & $\mathbf{29.68\pm0.80}$ \\
\midrule
AIME24
& TTRL & $32.22\pm1.92$ & $50.00\pm3.33$ & $47.78\pm1.92$ \\
& DARE & $36.67\pm3.34$ & $50.00\pm3.33$ & $46.67\pm3.34$ \\
& \textbf{RCTS} & $\mathbf{38.89\pm1.92}$ & $\mathbf{54.44\pm1.93}$ & $\mathbf{48.89\pm1.92}$ \\
\bottomrule
\end{tabular}
\end{table*}

\subsection{Sampling-Budget Control}

RCTS uses additional generations to construct reflection-conditioned teacher
signals. To test whether its gains can be explained simply by additional
query-only sampling, we increase DARE from $N=8$ to $N=24$ while keeping the
same framework, optimization setup, response-length limit, and hardware. We
also account for prompt and generated tokens per adaptation step.

\FloatBarrier
\begin{table*}[h]
\centering
\small
\caption{Sampling-budget control. RCTS token counts include student,
reflection, and teacher generations. The comparison is a token-budget control,
not an exact wall-clock match.}
\label{tab:sampling_budget_control}
\begin{tabular}{llccc}
\toprule
\textbf{Dataset} & \textbf{Method / sampling configuration} &
\textbf{Tokens / step (prompt / generated)} &
\textbf{P@1} & \textbf{Maj@8} \\
\midrule
MMLU-Hard
& DARE, $N=8$ query-only & 1.43k / 5.83k & 31.50 & 27.40 \\
& DARE, $N=24$ query-only & 4.30k / 17.50k & 30.14 & 27.40 \\
& \textbf{RCTS}, $8$ student + reflection + $8$ teacher
& 6.51k / 12.84k & \textbf{32.88} & \textbf{30.14} \\
\midrule
AMC23
& DARE, $N=8$ query-only & 1.31k / 19.81k & 80.00 & 90.00 \\
& DARE, $N=24$ query-only & 3.93k / 59.44k & 80.00 & \textbf{92.50} \\
& \textbf{RCTS}, $8$ student + reflection + $8$ teacher
& 8.19k / 41.17k & \textbf{82.50} & \textbf{92.50} \\
\bottomrule
\end{tabular}
\end{table*}

Increasing DARE to $N=24$ does not improve either MMLU-Hard metric and
improves only AMC23 Maj@8. RCTS retains higher P@1 on both datasets while
generating fewer tokens than DARE with $N=24$. Thus, additional query-only
sampling alone does not reproduce the RCTS gains.

\section{Sensitivity Analyses}
\label{app:sensitivity}

All main experiments use one shared default configuration:
$N=8$, $k=0.2$, $\beta_{\mathrm{KL}}=0.001$, and a 1,024-token reflection
context. We perform one-factor-at-a-time sensitivity analyses on
Qwen3-4B-Instruct-2507 and MMLU-Hard. No hyperparameter is tuned separately
for an individual benchmark.

\begin{table}[H]
\centering
\small
\caption{One-factor-at-a-time sensitivity analysis on MMLU-Hard.}
\label{tab:sensitivity_appendix}
\begin{tabular}{lcc}
\toprule
\textbf{Parameter} & \textbf{Value} & \textbf{P@1} \\
\midrule
$k$ & 0.10 & 31.50 \\
& \textbf{0.20} & \textbf{32.88} \\
& 0.40 & 28.76 \\
\midrule
$N$ & 4 & 30.14 \\
& \textbf{8} & 32.88 \\
& 16 & \textbf{35.62} \\
\midrule
$\beta_{\mathrm{KL}}$ & 0 & 30.14 \\
& \textbf{0.001} & \textbf{32.88} \\
& 0.01 & 31.50 \\
\midrule
Reflection context & 256 & 28.76 \\
(tokens) & 512 & 30.14 \\
& \textbf{1,024} & \textbf{32.88} \\
\bottomrule
\end{tabular}
\end{table}

Performance is stable for $k=0.1$--$0.2$ but decreases at $k=0.4$.
Increasing $N$ improves P@1 over the tested range, while $N=8$ provides a
practical accuracy--sampling-cost trade-off. Removing the KL anchor reduces
P@1 from 32.88 to 30.14, while a stronger
$\beta_{\mathrm{KL}}=0.01$ yields 31.50. Longer reflection context also
improves P@1 over the tested range, suggesting that the default configuration
is not an isolated sharp optimum.

\section{Additional Ablations on Reflection and Teacher Supervision}
\label{app:additional_ablations}

\subsection{Generic Self-Check Prompt}

One possible simplification is to remove trajectory-conditioned reflections
and teacher rollouts and instead use the same fixed self-check instruction for
every query. We evaluate this alternative by applying the following generic
instruction with standard TTRL:

\begin{quote}
\itshape
Solve the problem carefully. Before finalizing your answer, review your
reasoning for possible mistakes, verify the key steps, and correct any
inconsistency. Then provide the final answer in the required format.
\end{quote}

\begin{table}[h]
\centering
\small
\caption{Generic self-check prompting on MMLU-Hard.}
\label{tab:generic_selfcheck}
\begin{tabular}{lc}
\toprule
\textbf{Method} & \textbf{P@1} \\
\midrule
TTRL with default prompt & 28.76 \\
Generic Self-Check Prompt + TTRL & 30.14 \\
\textbf{RCTS with default student prompt} & \textbf{32.88} \\
\bottomrule
\end{tabular}
\end{table}

The fixed self-check prompt improves TTRL by 1.37 points but remains
2.75 points below RCTS. This result indicates that generic self-verification is
useful, but does not reproduce the benefit of trajectory-conditioned
reflection together with teacher-weighted supervision and CGTD.

Reflection-conditioned inference without parameter updates is also
non-uniform: P@1 changes from 24.66 to 26.02 on MMLU-Hard but from
23.33 to 20.00 on AIME24. Reflection context alone therefore does not explain
the query-only RCTS gains.

\subsection{Soft versus Hard Teacher Supervision}

To isolate whether the benefit of teacher-weighted supervision comes from the
soft answer distribution rather than merely using teacher-generated answers,
we keep the student and teacher rollouts, reflections, teacher trajectory
weights, query-level confidence, CGTD masks, and optimization unchanged.

The soft variant uses
\[
c_i^{\mathrm{soft}} = P_q^\tea(\alpha_i^\stu),
\]
whereas the hard variant collapses the same weighted teacher distribution to
its top-1 answer:
\[
c_i^{\mathrm{hard}}
=
\mathbf{1}
\left[
\alpha_i^\stu
=
\arg\max_{\alpha} P_q^\tea(\alpha)
\right].
\]

\begin{table}[H]
\centering
\small
\caption{Soft versus hard teacher supervision on MMLU-Hard.}
\label{tab:soft_hard_teacher}
\begin{tabular}{lc}
\toprule
\textbf{Teacher supervision} & \textbf{P@1} \\
\midrule
Hard top-1 + CGTD & 31.50 \\
\textbf{Soft TWS + CGTD (RCTS)} & \textbf{32.88} \\
\bottomrule
\end{tabular}
\end{table}

Soft supervision improves P@1 by 1.38 points in this controlled comparison.
Although the difference is modest on the 73-question benchmark, the result
supports retaining graded teacher agreement instead of collapsing the teacher
distribution to a single pseudo-label.

\end{document}